\documentclass[10pt,twocolumn,letterpaper]{article}
\usepackage[pagenumbers]{cvpr}

\definecolor{cvprblue}{rgb}{0.21,0.49,0.74}
\usepackage[pagebackref,breaklinks,colorlinks,allcolors=cvprblue]{hyperref}
\hypersetup{pdftitle={DemoEvo: Agentic Evolution beyond a Single Human Demonstration toward Deployable Robot Skills}, pdfauthor={Xin Chen, Bohang He, Tianyu Huang, Zipeng Ye, Yuchen Xie}}
\def\confName{CVPR}
\def\confYear{2027}
\newcommand{\method}{DemoEvo}

\usepackage{tikz}
\definecolor{evoA}{RGB}{255,184,0}
\definecolor{evoB}{RGB}{240,118,0}
\newsavebox{\gradbox}\newlength{\gradw}\newlength{\gradh}\newlength{\gradd}
\newcommand{\gradtext}[1]{\leavevmode{\sbox{\gradbox}{#1}%
  \setlength{\gradw}{\wd\gradbox}\setlength{\gradh}{\ht\gradbox}\setlength{\gradd}{\dp\gradbox}%
  \rlap{\pdfsave\pdfliteral{7 Tr}\rlap{\usebox{\gradbox}}\pdfliteral{0 Tr}%
    \tikz[baseline=0pt]{\shade[left color=evoA, right color=evoB] (0,-\gradd) rectangle (\gradw,\gradh);}%
    \hskip-\gradw\pdfrestore}\hskip\gradw}}
\newcommand{\brandbar}{\begin{tikzpicture}[remember picture,overlay]
  \node[anchor=north east, inner sep=0pt] at ([xshift=-0.8125in,yshift=-0.42in]current page.north east) {%
    \raisebox{-0.5\height}{\includegraphics[height=0.66cm]{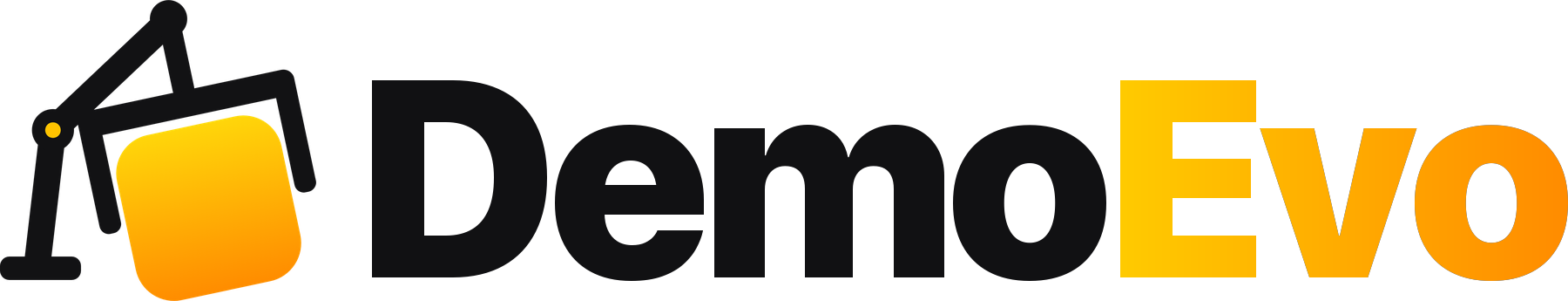}}\hspace{0.24cm}%
    \raisebox{-0.5\height}{\color[gray]{0.78}\rule{0.5pt}{0.46cm}}\hspace{0.24cm}%
    \raisebox{-0.5\height}{\includegraphics[height=0.44cm]{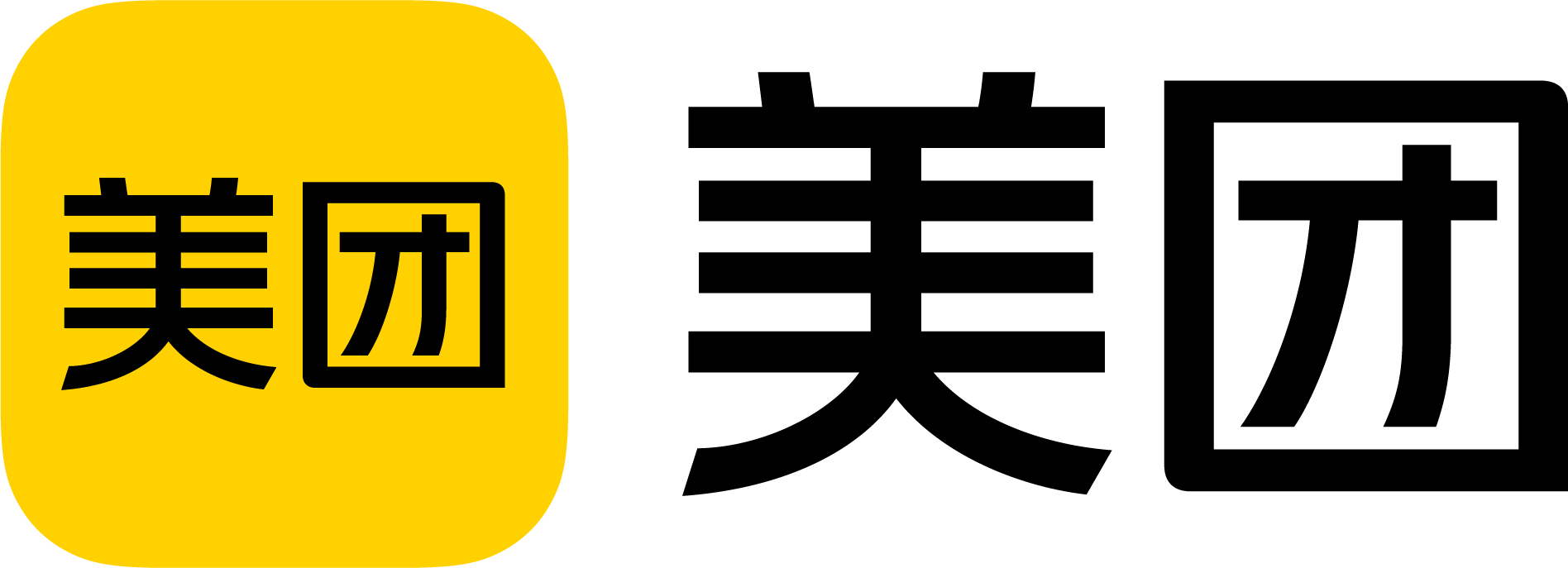}}\hspace{0.26cm}%
    \raisebox{-0.5\height}{\includegraphics[height=0.52cm]{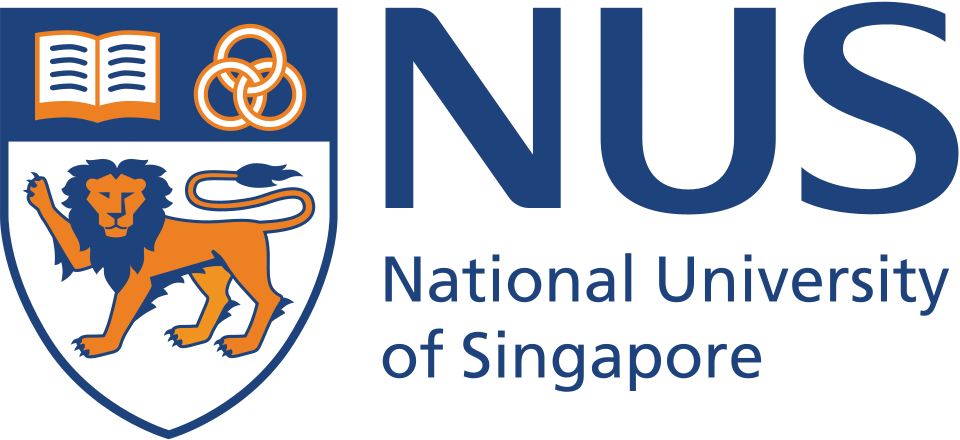}}};
\end{tikzpicture}}
\newif\ifshownotes \shownotesfalse

\title{\protect\brandbar Demo\protect\gradtext{Evo}: Agentic Evolution beyond a Single Human Demonstration toward Deployable Robot Skills}
\author{%
Xin Chen\textsuperscript{1,2}\qquad Bohang He\textsuperscript{1}\qquad Tianyu Huang\textsuperscript{1}\qquad Zipeng Ye\textsuperscript{1,*}\qquad Yuchen Xie\textsuperscript{1}\\[3pt]
{\normalsize \textsuperscript{1}Meituan\qquad \textsuperscript{2}National University of Singapore}\\[7pt]
{\normalsize Project page: \url{https://xinchen-stars.github.io/demoevo-website/}}}
\begin{document}
\twocolumn[{%
\renewcommand\twocolumn[1][]{#1}%
\maketitle
\vspace{-1.2em}
\begin{center}
\captionsetup{type=figure}
\setlength{\unitlength}{\linewidth}%
\begin{picture}(1,0.53385)
\put(0,0){\includegraphics[width=\linewidth]{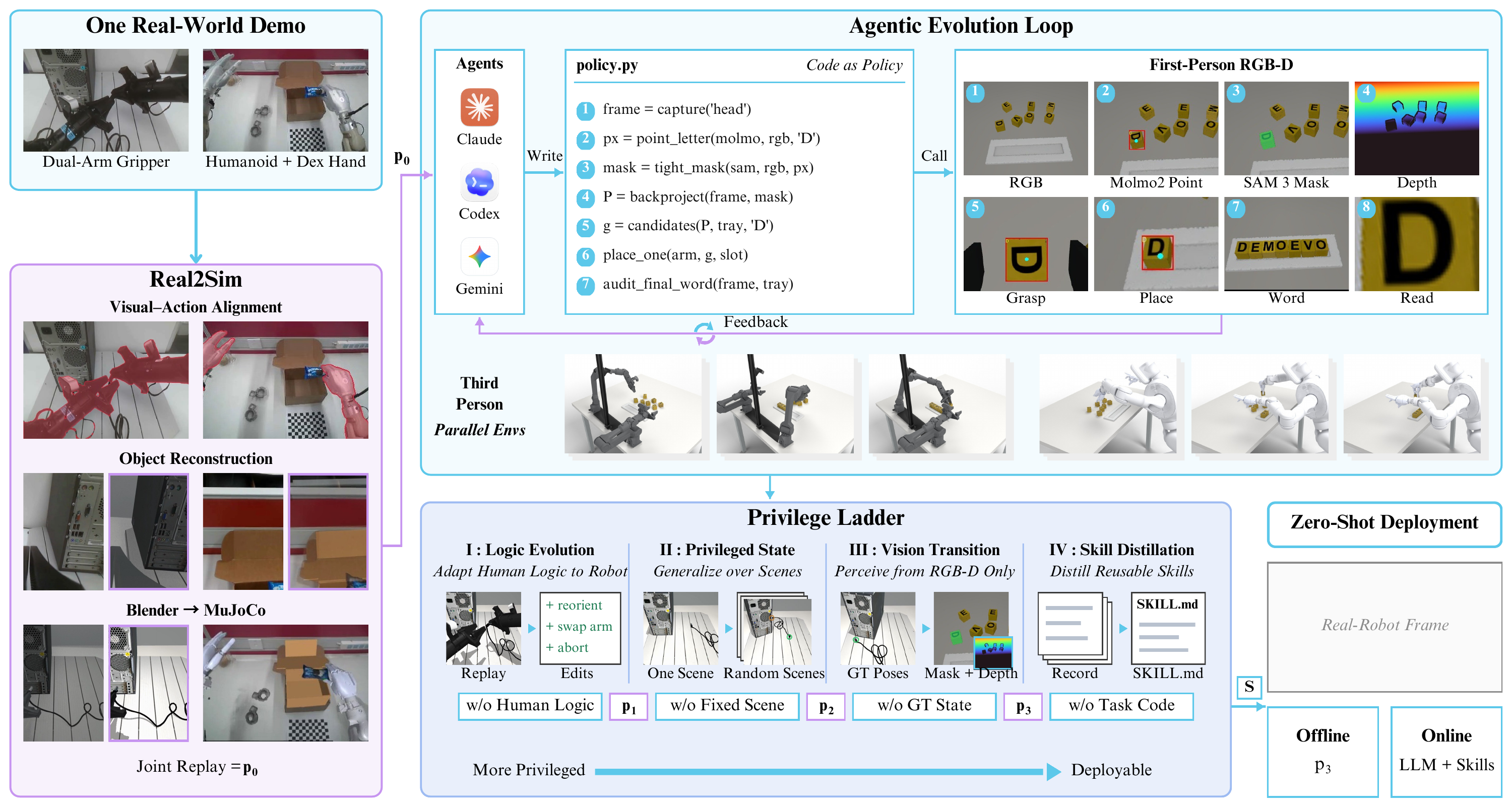}}
\put(0.1320,0.2420){\color[RGB]{248,242,252}\rule{0.1150\linewidth}{0.0830\linewidth}}
\put(0.1340,0.2434){\includegraphics[width=0.1100\linewidth,height=0.0785\linewidth]{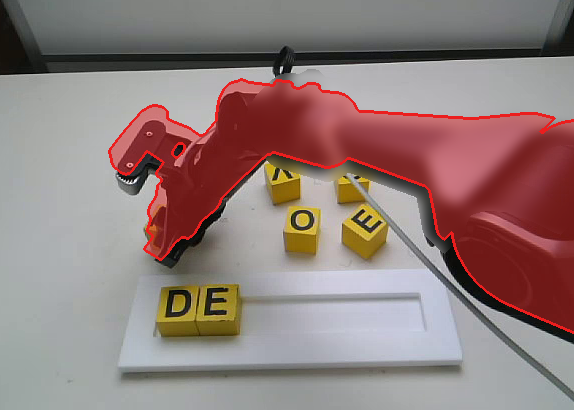}}
\put(0.0125,0.1421){\color[RGB]{248,242,252}\rule{0.1190\linewidth}{0.0830\linewidth}}
\put(0.0150,0.1435){\includegraphics[width=0.1090\linewidth,height=0.0785\linewidth]{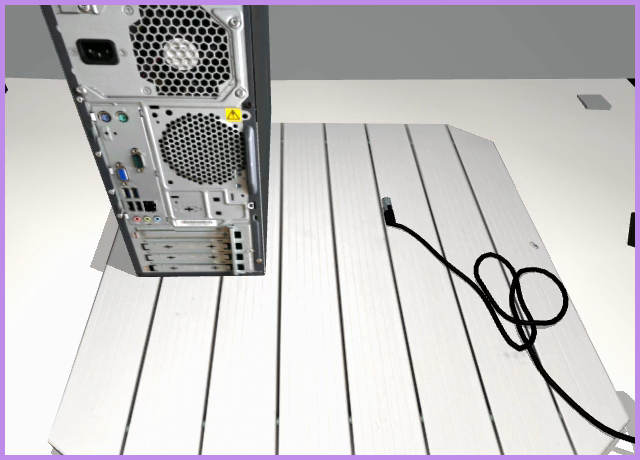}}
\put(0.1320,0.1421){\color[RGB]{248,242,252}\rule{0.1150\linewidth}{0.0830\linewidth}}
\put(0.1340,0.1435){\includegraphics[width=0.1100\linewidth,height=0.0785\linewidth]{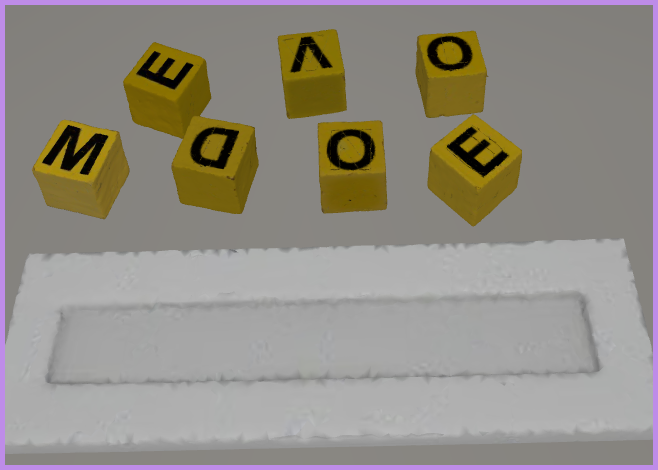}}
\put(0.1320,0.0421){\color[RGB]{248,242,252}\rule{0.1150\linewidth}{0.0830\linewidth}}
\put(0.1340,0.0435){\includegraphics[width=0.1100\linewidth,height=0.0785\linewidth]{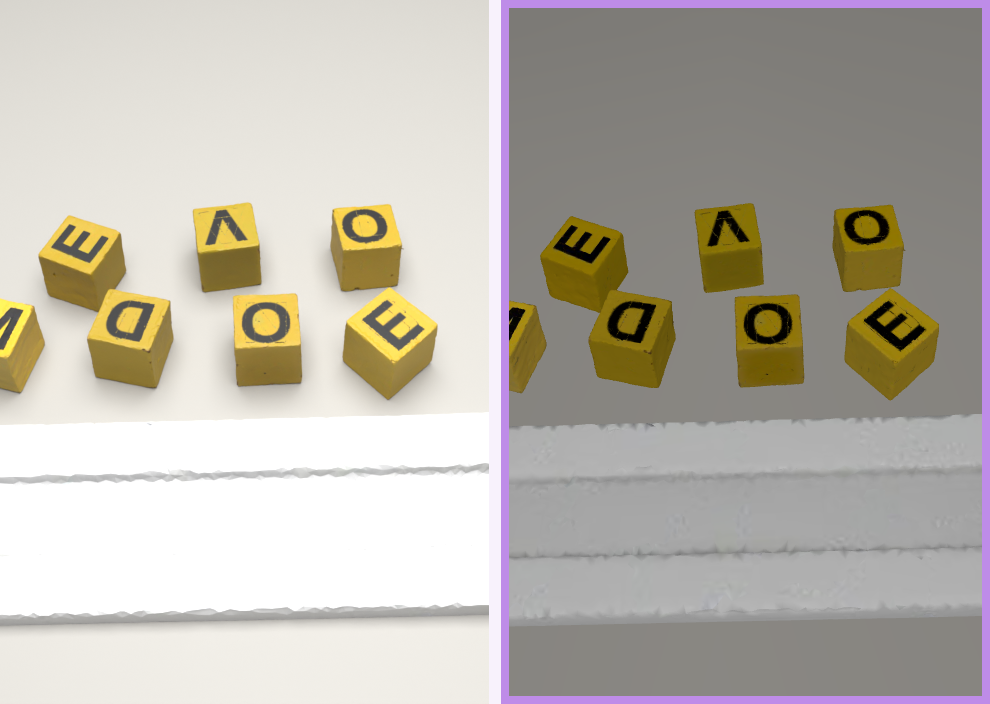}}
\put(0.131,0.4179){\color[RGB]{243,251,254}\rule{0.117\linewidth}{0.0860\linewidth}}
\put(0.1340,0.4340){\includegraphics[width=0.1090\linewidth,height=0.0678\linewidth]{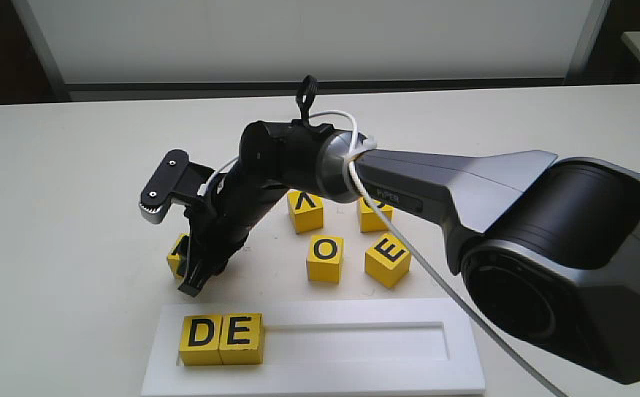}}
\put(0.1885,0.4222){\makebox(0,0)[b]{\fontsize{5.9}{6}\selectfont Letter Blocks}}
\put(0.020,0.4191){\color[RGB]{243,251,254}\rule{0.102\linewidth}{0.0144\linewidth}}
\put(0.0695,0.4222){\makebox(0,0)[b]{\fontsize{5.9}{6}\selectfont Ethernet Insertion}}
\put(0.8393,0.0762){\includegraphics[width=0.1534\linewidth]{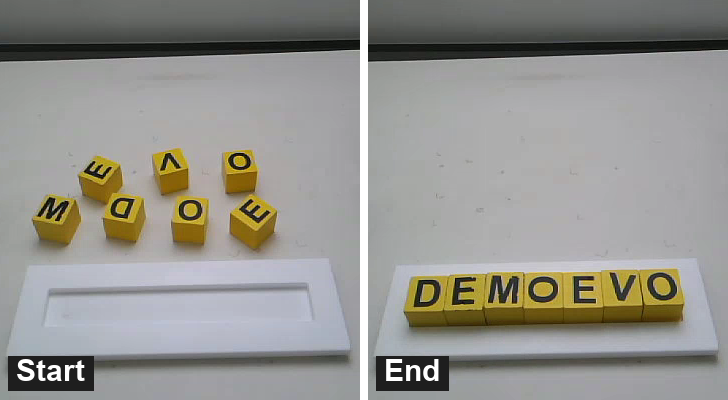}}
\put(0.8418,0.1505){\setlength{\fboxsep}{1.2pt}\colorbox{black!75}{\textcolor{white}{\fontsize{5.5}{6}\selectfont\bfseries Real robot}}}
\end{picture}
\captionof{figure}{\method\ evolves one human demonstration into deployable skills. Real2Sim aligns the reconstructed scene with the real views; the replayed joints form $p_0$. A coding agent writes, runs, and repairs code-as-policy programs in parallel simulated environments; each rung of the privilege ladder removes one dependency (human logic, fixed scene, ground-truth state, task-specific code), yielding an offline vision-only program $p_3$ and skills $S$ for an online LLM agent. Code is abbreviated. Bottom right: the real robot spelling \texttt{DEMOEVO} from a layout with rotated and upside-down blocks.}
\label{fig:overview}
\end{center}
\vspace{0.6em}
}]

{\renewcommand{\thefootnote}{*}\footnotetext{Corresponding author.}}
\begin{abstract}
Long-horizon, fine-grained manipulation requires a sequence of precise grasps, handovers, and placements. A small error early in the sequence can spoil a later contact. Collecting demonstrations by teleoperation takes time because an operator must guide the robot through each step. Even a successful demonstration records only the grasps and corrections used in that layout. A block that can be placed directly in that layout may need to be set down and regrasped when its starting orientation changes.
\method\ uses one teleoperated demonstration per task to initialize a robot program in a reconstructed simulator. A coding agent revises the program across layouts, first with ground-truth object poses and then with RGB-D observations. The resulting vision-only program runs offline. An LLM also distills program edits and execution outcomes into natural-language skills for an online agent.
After adapting to two target words in simulation, the vision-only program succeeds on 96\% of held-out letter layouts with arbitrary block headings. We freeze the program for zero-shot deployment on the real robot, where it spells both words across three layouts. On Ethernet insertion, the vision-only program succeeds in 61\% of simulated episodes and in all four real-robot trials. In simulation, skills distilled on one word transfer unchanged to the other. Across both words, they raise the online agent's success rate from 25\% to 70\%, reduce mean motion commands per episode by 38\%, and reduce median token use per episode by 37\%.
\end{abstract}

\section{Introduction}
\label{sec:intro}
Consider a robot placing a letter block upright in a narrow tray. A block that starts upright and aligned with its slot can be placed directly. Change its starting orientation and the turn needed for placement can exceed the wrist's range. The robot can set the block down, grasp it from a new angle, and finish the turn. Discovering when to add such a step is central to learning from a single demonstration. On 100 held-out simulated letter layouts, our final program completes 97 arrangements. Disabling its reorientation and relocation step leaves just one success on those same layouts.

A demonstration provides both a sequence of actions and a scene in which those actions worked. Imitation policies learn from recorded actions~\cite{chi2023diffusion,zhao2023act}, and demonstration-conditioned agents use them as context at execution time~\cite{liu2026roboicl,cheng2026context}. We use the recording to reconstruct the scene and replay the operator's movements as an initial program. This gives a coding agent~\cite{liang2022code,huang2023voxposer,lu2026aspire} a working grasp, handover, or placement sequence to revise. It can then change an arm assignment or insert a regrasp and test the consequences across layouts without collecting another demonstration.

\method\ develops the program in four stages (Fig.~\ref{fig:overview}). The agent first revises the demonstrated sequence in the reconstructed scene. It then reads exact object poses while revising the program on randomized layouts, so it can test a change in manipulation logic before it must also solve perception. Privileged teachers exploit a similar distinction in driving and locomotion~\cite{chen2020cheating,lee2020quadruped}. Here the program itself must eventually run from the robot's cameras. In the third stage, we revoke access to simulator state and give the agent successful and failed simulated executions as in-context examples. It replaces pose queries with RGB-D estimates and revises the actions that fail under sensor noise. The fourth stage distills the programs and execution reports into written skills that a general language-model agent can consult online.

We evaluate the vision-only program on two bimanual tasks. For letter arrangement, the demonstration spells a different word from either evaluation target. Before word-specific adaptation, the program succeeds on 115 of 200 held-out layouts for \texttt{DEMOEVO} and \texttt{IMPROVE}. Revisions on separate simulated development layouts raise this to 192/200. For zero-shot deployment, we freeze the revised program and run it with the calibrated cameras on the physical robot. It spells \texttt{DEMOEVO} from two layouts, including one with rotated and upside-down blocks, and \texttt{IMPROVE} from a third. For Ethernet insertion, the vision-only program completes the grasp, handover, and insertion in 91/150 simulated episodes across 50 held-out layouts, and in all four trials on the real robot.

The written skills support a different form of reuse. We distill them on \texttt{DEMOEVO} and give the same document to the online agent for both words. On 20 held-out simulated layouts, Opus~5.5 succeeds in 14 episodes with the skills and five without them. Mean motion commands per episode fall from 312 to 194 (38\%), and median token use per episode falls from 76M to 48M (37\%), including cached tokens. Seven of the ten \texttt{IMPROVE} episodes succeed with the unchanged document. It also helps other models: Sonnet~5.5 1/10$\to$6/10, GPT-6 Astra 0/10$\to$6/10.

\section{Related Work}
\label{sec:related}
\paragraph{Learning from demonstration.}
Behavior cloning methods such as Diffusion Policy and ACT learn action models from demonstration datasets~\cite{chi2023diffusion,zhao2023act}, and demonstration quality strongly affects the learned policy~\cite{mandlekar2021offline}. MimicGen and DexMimicGen expand a handful of human demonstrations into large simulated datasets~\cite{mandlekar2023mimicgen,jiang2024dexmimicgen}, DITTO transfers a demonstrated trajectory to new scenes~\cite{heppert2024ditto}, and one-shot imitation conditions a trained policy on a new example~\cite{duan2017oneshot,dasari2021oneshot}. They reproduce the demonstrated behavior; \method\ improves on it.

\paragraph{Real-to-sim-to-real.}
RialTo improves policies in digital twins reconstructed from real scenes~\cite{torne2024rialto}, Diff-LfD optimizes contacts through differentiable simulation~\cite{zhu2023difflfd}, and randomization addresses visual and dynamics gaps~\cite{tobin2017randomization,peng2017dynamics}. We share this pattern, but our agent revises programs rather than tuning weights or contact plans.

\paragraph{Code as policies.}
Code as Policies, ProgPrompt, and VoxPoser express robot behavior as programs generated by language models~\cite{liang2022code,singh2022progprompt,huang2023voxposer}; Eureka, Text2Reward, and DrEureka generate and evolve reward and randomization programs~\cite{ma2023eureka,xie2023text2reward,ma2024dreureka}. SimEX develops a robot toolbox through simulated experiments without demonstrations~\cite{hu2026simex}, and ASPIRE writes and repairs code-as-policy programs through evolutionary search while compounding a skill library~\cite{lu2026aspire}. \method\ instead starts from a real demonstration and moves the evolved behavior from privileged state to deployable perception.

\paragraph{Experience reuse.}
Self-Refine and Reflexion reuse feedback to revise outputs and decisions~\cite{madaan2023selfrefine,shinn2023reflexion}. ICAL abstracts imperfect demonstrations into refined examples for later in-context use~\cite{sarch2024vlm}, SAIL refines trajectories at test time with an archive of successful ones~\cite{sato2026sail}, and Voyager accumulates an executable skill library in Minecraft~\cite{wang2023voyager}. RoboICL, GPT-Policy, ICRT, and RICL condition robot agents and policies on demonstrations at execution time~\cite{liu2026roboicl,cheng2026context,fu2024icrt,sridhar2025ricl}. In \method, simulated executions serve as in-context examples for the vision transition, and the evolution history is distilled into skills for a general agent.

\paragraph{Privileged teachers.}
Learning by Cheating trains a driving policy with privileged state and distills it to vision~\cite{chen2020cheating}, and teacher--student training enables robust legged locomotion~\cite{lee2020quadruped}; both distill neural policies by imitation. Skill2Real uses privileged simulation evidence to diagnose outcomes and validate updates. Its learned skills act through a shared API using public observations~\cite{he2026skill2real}. In \method, the programs themselves first read privileged state and are then rebuilt to run from perception, through agentic repair rather than supervised regression.

\begin{figure}[!t]
\centering
\includegraphics[width=\linewidth]{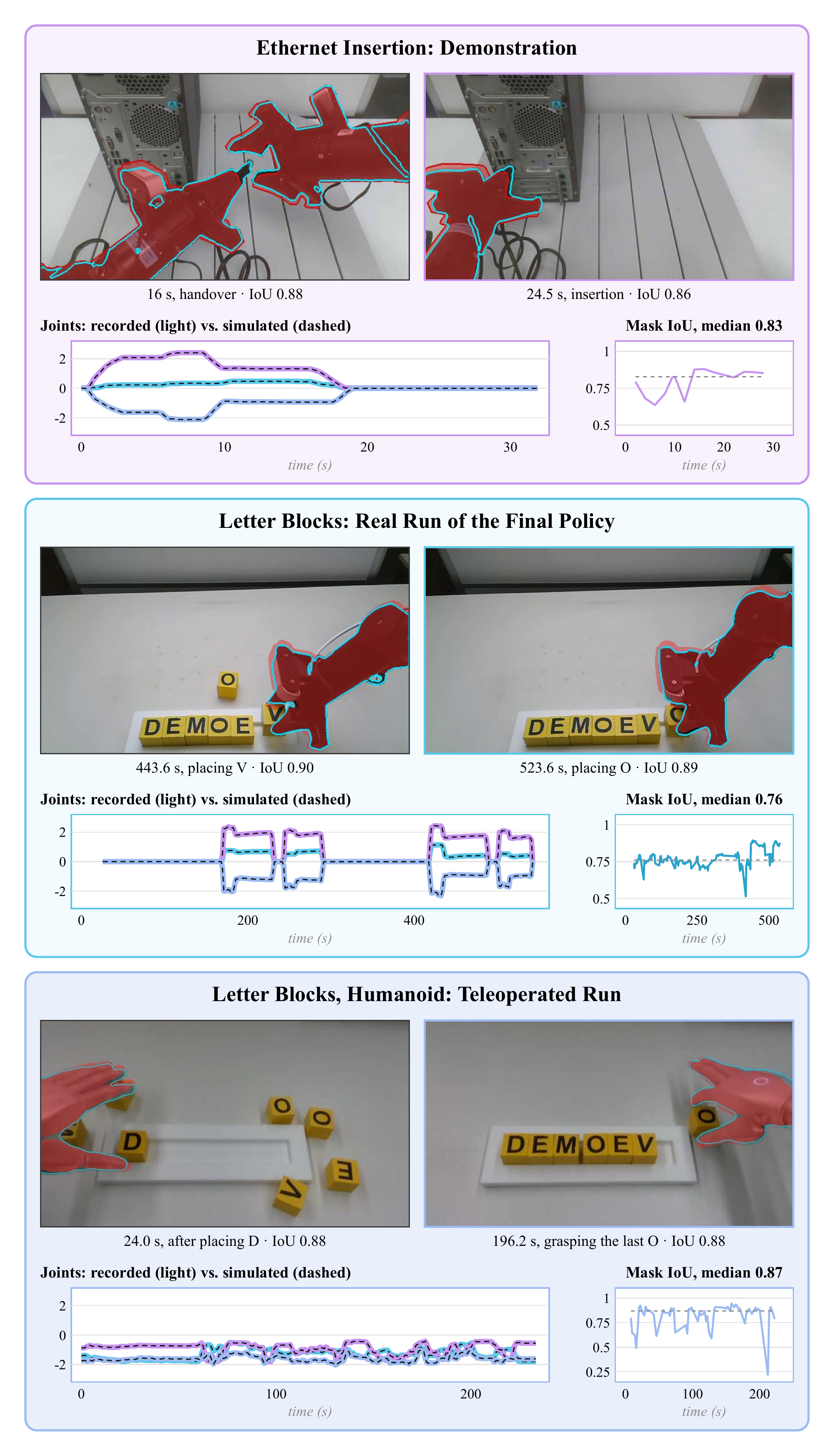}
\caption{Visual--action alignment of the reconstruction, head camera. Images: the robot model projected from the recorded joints (red) against the segmented real arm or hand (cyan contour). Curves: three recorded arm joints (light) and their simulated replay (dashed), which deviates by at most 0.02--0.03\,rad. Right: mask IoU over the episode. Head extrinsics: fitted to robot silhouettes (gripper arms; IoU checks consistency) or an earlier calibration plus a $0.7^\circ$ rotation fitted on disjoint frames (humanoid). The humanoid run is a teleoperated reconstruction check only: it is not used for evolution, and its open-loop physical replay seats 4 of the 7 blocks (7 of 7 only after tuning contact parameters and start poses on this recording; Supp.~G).}
\label{fig:real2sim}
\end{figure}

\section{Problem Formulation}
\label{sec:problem}
We are given a task instruction $g$ and one successful teleoperated execution $\tau_{\mathrm{H}}$ recorded in a real scene $x_0$. Reconstruction yields a simulator in which we sample layouts from a stage-specific distribution $\mathcal X_k$. A policy is an executable program $p$ that interacts with the scene through an interface $\mathcal I$, which determines what the program may observe and call. Executing $p$ in scene $x$ yields a trajectory $\tau(p,x)$ with completion score $c(\tau)\in[0,1]$ and execution cost $\ell(\tau)$, measured as robot motion time.

\method\ proceeds through interfaces of decreasing privilege,
\begin{equation}
 \mathcal I_1 \supset \mathcal I_2 \supset \mathcal I_3 \supseteq \mathcal I_{\mathrm{real}},
\end{equation}
where $\mathcal I_1$ exposes the full simulator state in the nominal scene $x_0$, $\mathcal I_2$ exposes ground-truth object states in scenes $x\sim\mathcal X_2$, and $\mathcal I_3$ exposes only robot proprioception and camera observations matching the real sensors. At stage $k$, an agent $G$ revises the program to maximize
\begin{equation}
 J_k(p)=\mathbb E_{x\sim\mathcal X_k}\big[c(\tau(p,x))\big]
 \quad\text{s.t. } p \text{ uses only } \mathcal I_k .
 \label{eq:objective}
\end{equation}
Stage~1 uses only the demonstrated layout $x_0$. For letters, $\mathcal X_2$ varies block positions, letter order, and tray pose at fixed block headings. $\mathcal X_3$ also varies block headings. For Ethernet, the randomized layouts vary the poses of the cable and the computer case. We report letter completion in blocks out of seven and Ethernet completion as a fraction of five ordered subgoals. In Eq.~\ref{eq:objective}, letter completion is expressed as a fraction of seven. Among programs with comparable completion, we prefer lower expected motion time $\ell$. Each stage starts from the artifacts of the previous one, and $p_k$ denotes the program frozen after stage $k$. A final stage distills the accumulated record into a natural-language skill document $S$ that a general agent $A$ reads when acting through $\mathcal I_{\mathrm{real}}$. The deployable outputs are the program $p_3$ and the pair $(A,S)$; neither may use information unavailable on the real robot.

\section{\method}
\label{sec:method}

\subsection{Stage 1: Logic Evolution}
\label{sec:stage1}
\paragraph{Reconstruction.}
From the teleoperation video and robot logs, we reconstruct both arms, the task objects, and the fixtures in MuJoCo~\cite{todorov2012mujoco}, fitting camera extrinsics by registering the projected scene to the real images (Fig.~\ref{fig:real2sim}; Supp.~G). Replaying the recorded joints reproduces the demonstrated outcome at matching timestamps; this replay is the initial program $p_0$, which follows the human operation order.

\paragraph{Logic evolution.}
The coding agent receives $p_0$, the task instruction, and execution feedback, and proposes a revision $p'=G(p_i,F_i,g)$. The feedback $F_i$ contains the completion score, per-subgoal outcomes, contact and penetration events, reachability violations, and motion time. Beyond tuning continuous parameters, the agent may change \emph{which} arm handles a subtask, \emph{in what order} objects are processed, and \emph{which intermediate states} are inserted, such as a reorientation or staging pose. With $\bar c$ the mean completion over evaluation scenes and $\Phi(p)$ the set of observed failure modes, $p_{i+1}=p'$ if
\begin{equation}
 \bar c(p')\ge\bar c(p_i)\;\wedge\;\big[\ell(p')<\ell(p_i)\,\vee\,\Phi(p')\subsetneq\Phi(p_i)\big],
 \label{eq:accept}
\end{equation}
and otherwise $p_{i+1}=p_i$.

\subsection{Stage 2: Privileged State}
\label{sec:stage2}
The evolved logic is then exposed to randomized scenes $x\sim\mathcal X_2$, such as permuted and displaced letter blocks or a displaced cable and computer case. The program reads ground-truth object poses through $\mathcal I_2$ and is scored by its mean completion over development scenes. Failures on individual scenes, with their execution traces, are returned to the agent, which generalizes the logic by replacing fixed coordinates with object-relative targets, selecting arms by reachability, and adding recovery branches. Because the inputs are exact, failures stem from the logic rather than from perception.

\paragraph{New embodiment.}
To move a task to a new robot, we replace the robot model and keep the task, randomization, and success criteria. The agent starts from the program evolved on the first robot instead of a reconstructed demonstration and rewrites the body-dependent steps against the same feedback; no new demonstration is recorded.

\begin{figure}[t]
\centering
\includegraphics[width=\linewidth]{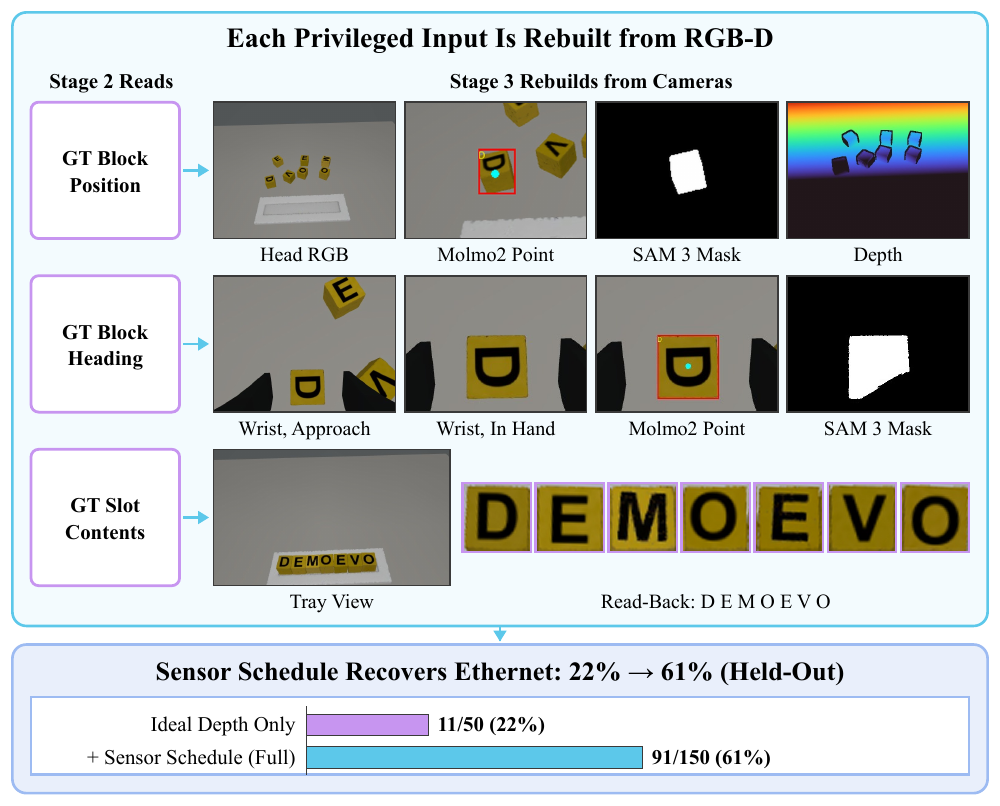}
\caption{Removing privileged state. Each ground-truth quantity that the stage-2 program reads is rebuilt from RGB-D: block position from the head camera (Molmo2 point, SAM~3 mask, depth), block heading from the wrist cameras, and slot contents from a final read-back of the tray. Bottom: Ethernet success under the real-sensor model when revised on ideal depth only (Table~\ref{tab:ablation}) and under the sensor-realism schedule (Table~\ref{tab:ladder}).}
\label{fig:vision}
\end{figure}

\begin{figure*}[t]
\centering
\includegraphics[width=\linewidth]{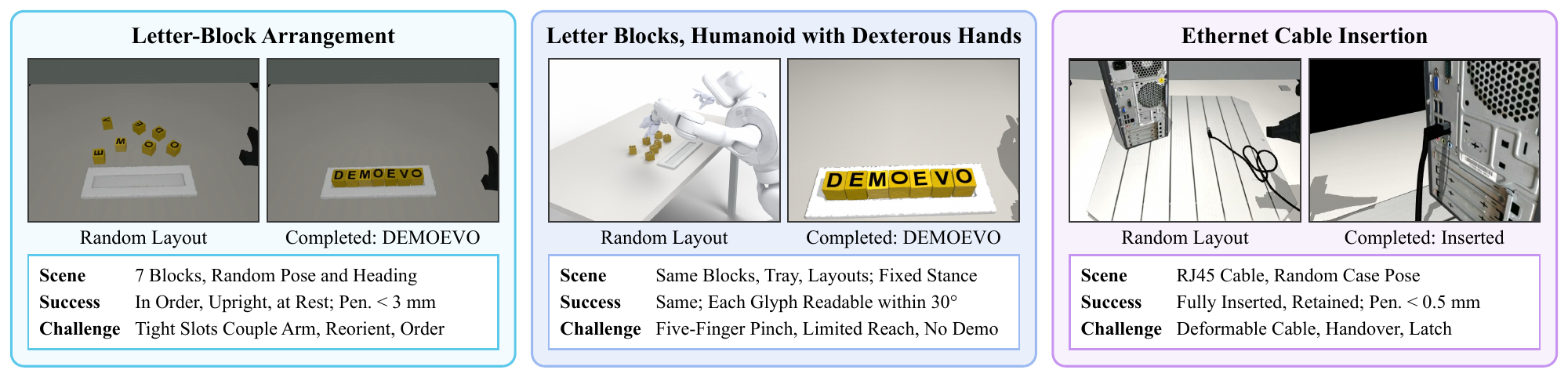}
\caption{The tasks in simulation. For each: a random initial layout and the completed state, followed by what is randomized, the success criterion, and the main difficulty. The middle panel is the letter task on the second embodiment, a humanoid with five-finger hands.}
\label{fig:tasks}
\end{figure*}

\subsection{Stage 3: Vision Transition}
\label{sec:stage3}
Instead of swapping in a generic pose estimator, the agent writes a camera-based perception interface for every privileged quantity the stage-2 program reads, such as a block's slot index and heading or the plug's in-hand pose. We use open-vocabulary pointing with Molmo2~\cite{clark2026molmo2}, segmentation with SAM~3~\cite{carion2026sam3}, and back-projected depth; no object CAD models or grasp networks are used (Fig.~\ref{fig:vision}). For letters, the scene distribution also widens here to the real robot's arbitrary block headings, and the agent adds staged regrasps for turns beyond one wrist rotation.

\paragraph{Execution examples.}
Stage-2 executions are recorded with the camera observations the vision program will see, yielding successful and failed examples $\mathcal E^{+}$ and $\mathcal E^{-}$, the latter with failure labels. The agent conditions every revision on them,
\begin{equation}
 p'=G\big(p_i,F_i,g,\mathcal E^{+},\mathcal E^{-}\big), \quad p \text{ uses only } \mathcal I_3 ,
 \label{eq:stage3}
\end{equation}
and accepts it under Eq.~\eqref{eq:accept}. The examples show which visual evidence corresponds to the states the logic depends on, and which mistakes lead to failure.

\paragraph{Revoking privilege.}
To ensure that the vision program cannot read simulator state, the ground-truth interfaces raise errors, ground-truth files of held-out scenes are made unreadable, and agent commands are audited. Sensor realism increases progressively over sensor models $\sigma_1,\dots,\sigma_M$, from ideal rendered depth to a model of the real sensor's missing rows, noise, and edge dropout. Under $\sigma_m$ the agent optimizes
\begin{equation}
 J_3^{(m)}(p)=\mathbb E_{x\sim\mathcal X_3}\big[c\big(\tau(p,x;\sigma_m)\big)\big],
 \label{eq:schedule}
\end{equation}
starting from the program obtained under $\sigma_{m-1}$, so that it repairs the failures introduced by each change in turn.

\subsection{Stage 4: Skill Distillation}
\label{sec:stage4}
An LLM summarizes the record of stages 1--3 (program versions, edits, and success and failure reports) into a skill document $S$ whose entries take the form \emph{trigger} $\rightarrow$ \emph{method} $\rightarrow$ \emph{evidence}, \eg, ``if the target slot is adjacent to an occupied slot, approach with an offset and slide in at low height, because direct descents collided in the recorded failures,'' along with a short file of scene facts. The document is refined using reports from agents that use it, and a revision is kept only if it improves completion on development scenes.

\paragraph{Deployment.}
In the \emph{offline} mode, the frozen vision-only program $p_3$ runs on the robot with no model calls beyond perception. In the \emph{online} mode, a general LLM agent $A$ reads $S$ and controls the robot through a generic interface: observing images, pointing to objects, projecting image points with depth or known heights, checking reachability, and commanding end-effector targets and the gripper. It needs no task-specific program; the interface and skill statistics are in Supp.~E.

\begin{table}[t]
\centering
\small
\setlength{\tabcolsep}{4pt}
\begin{tabular}{lccc}
\toprule
Program & Input & Letters & Ethernet \\
\midrule
\multicolumn{4}{l}{\emph{Baselines}} \\
Warped demo replay & GT & 0 & 0 \\
ASPIRE-style, no demo & GT$^{a}$ & 72.5 & 2 \\
\midrule
\multicolumn{4}{l}{\emph{\method\ along the privilege ladder}} \\
Initial program $p_0$ & GT & 0 & 0 \\
Stage 1: revise task logic & GT & 0$^{c}$ & 28$^{c}$ \\
Stage 2: revise across layouts & GT & 83 & 96 \\
Stage 2, vision swapped in & RGB-D & 1 & 38 \\
\textbf{Stage 3: revise with vision} & \textbf{RGB-D} & \textbf{95}$^{b}$ & \textbf{61} \\
\bottomrule
\end{tabular}
\caption{Success (\% of episodes) of offline programs on new simulated layouts. Letters: 200 fixed-heading layouts of the target words (100 per word); Ethernet: 50 layouts (final row: three runs, $n{=}150$). The final program estimates object states from RGB-D and can read robot proprioception. GT denotes ground-truth object state. $^{a}$GT grasp and placement checks for letters; on Ethernet it starts after a successful handover. $^{b}$At arbitrary block headings: 96\% (stage~2: 1.5\%). $^{c}$Nearest saved stage-1 snapshot; letters run with its own IK check logged, not enforced. It solves 48/50 on the demonstration word. Completion and time: Supp.~A.}
\label{tab:ladder}
\end{table}

\section{Tasks}
\label{sec:tasks}
Both tasks use a bimanual platform with two 6-DoF parallel-gripper arms, a head camera, and a wrist camera on each arm, all RGB-D (Fig.~\ref{fig:tasks}). The letter task is also transferred to a second embodiment, a humanoid upper body with two 7-DoF arms and five-finger dexterous hands.

\paragraph{Letter blocks.}
Seven letter blocks lie on the table at random positions and headings. The robot must place them into a slotted tray so that the tray spells a target word. We use the words \texttt{DEMOEVO} and \texttt{IMPROVE}; the repeated letters in \texttt{DEMOEVO} are interchangeable, so the policy also decides which copy to use. Tight slot clearance couples arm choice, reorientation, and placement order. Success requires seven blocks in the channel in the correct order, upright, legible, and at rest; no penetration above 3\,mm; and a stable bilateral grasp throughout transport.
The demonstration and stages 1--3 used a different seven-letter word; the stage-3 policy is then adapted to the target words by the same revision loop on development layouts, which raises held-out success from 115/200 to 192/200.

\paragraph{Letter blocks on a humanoid.}
The same blocks, tray, layout randomization, and success criteria are used with the humanoid, which stands in a fixed stance in front of the table and grasps each block between thumb and index finger. Legibility is checked as for the gripper arms: every glyph within $30^\circ$ of its readable heading. The open hand needs about 8.5\,cm of free space around a block, and adjacent blocks in the tray are 0.3\,mm apart, so the parallel-gripper strategy does not carry over directly.

\paragraph{Ethernet insertion.}
An RJ45 cable lies on the table and a computer case is placed at a random pose. The robot picks up the plug with one arm, hands it to the other, aligns it with the port, and inserts it until the latch engages. Strict success requires full insertion, the plug retained after release, and penetration below 0.5\,mm.

\begin{figure*}[t]
\centering
\includegraphics[width=\linewidth]{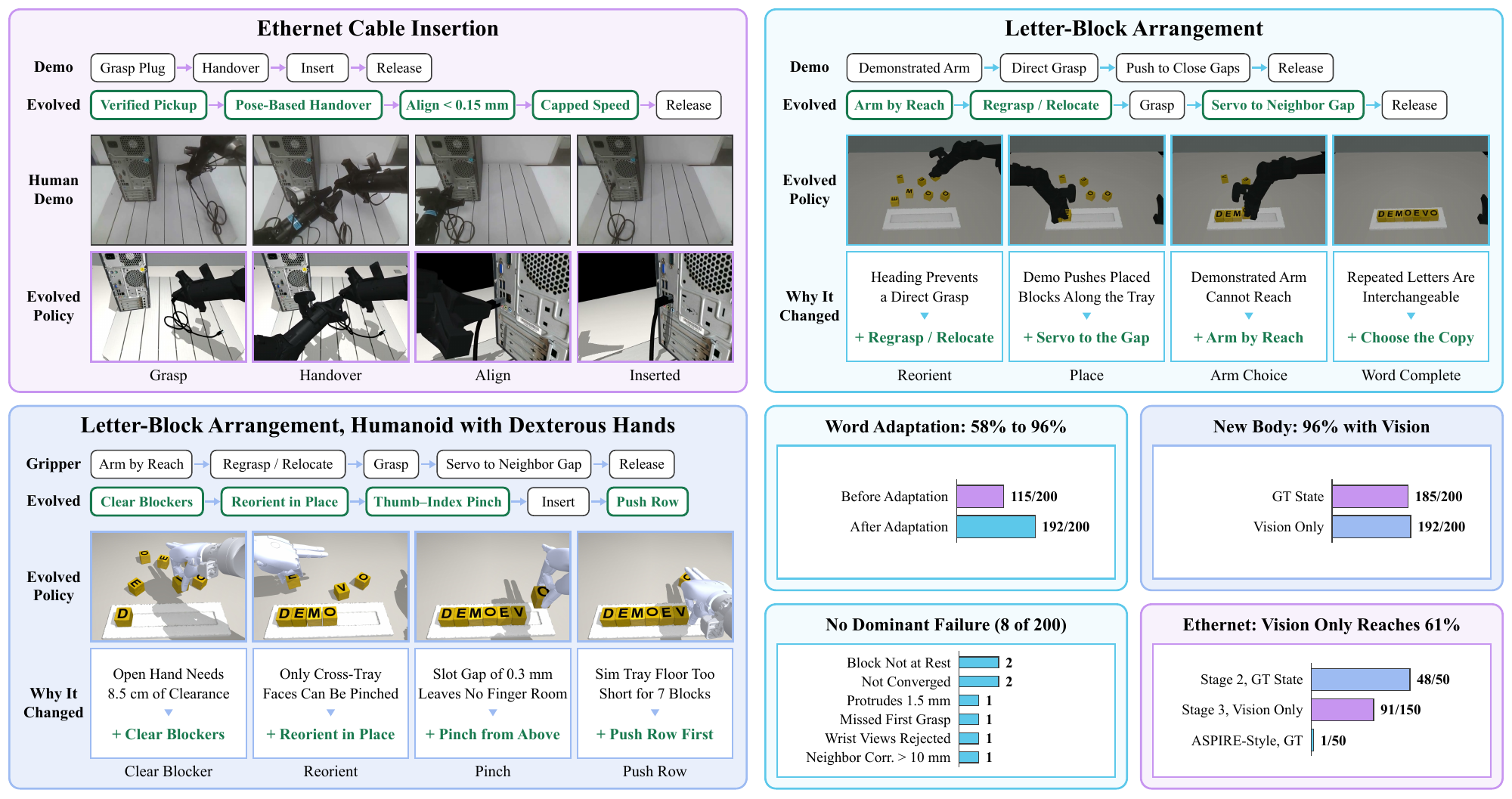}
\caption{What evolution changes. Each panel shows the starting step sequence (top) and the evolved one (bottom); green steps are structural edits. Ethernet: demonstration vs.\ evolved policy at matching subgoals. Letters: the evolved gripper-arm policy with the reason for each edit, and the humanoid's edits to it. Charts (held-out layouts): letter success before/after word adaptation and causes of its 8 failures; humanoid with GT state and from vision (layouts reachable from its stance); Ethernet with and without GT state.}
\label{fig:behavior}
\end{figure*}

\section{Experiments}
\label{sec:experiments}
We ask whether evolution goes beyond the demonstration (Q1), whether performance survives the move to vision (Q2), whether distilled skills enable a general LLM agent (Q3), and whether the evolved program transfers to the real robot (Q4).

\subsection{Setup}
The offline programs in Table~\ref{tab:ladder} share held-out evaluation layouts within each task. We report Ethernet stage-3 uncertainty by resampling layouts, keeping repeated executions of each layout together. Supp.~A gives the seeds, development pools, and randomization ranges.

\paragraph{Baselines.}
\emph{Demo replay} executes the human demonstration with its trajectory warped to the observed object poses. \emph{Initial program} is $p_0$ without evolution. \emph{ASPIRE-style evolution} reimplements~\cite{lu2026aspire}, evolving programs and a skill library without a demonstration for five rounds of eight candidates; on Ethernet it is given the grasp, handover, and ground-truth state.

\subsection{Q1--Q2: Privilege Ladder}
\label{sec:exp-ladder}
\paragraph{Letters.}
Table~\ref{tab:ladder} evaluates every available checkpoint on 200 fixed-heading layouts of the target words, the distribution stage~2 was developed on, in the scene used for vision. Stage~1 was revised only on the demonstrated scene and keeps the demonstrated grasps; when blocks change slots these are out of reach, so it places 2.5 blocks on average and solves none. With ground-truth poses stage~2 solves 166/200 (200/200 in the demonstration scene). With vision swapped in it solves 2/200, as its open-loop grasps cannot absorb millimeter-level bias. Stage~3 changes both perception and manipulation logic and solves 190/200. Its vision program chooses an arm by reach, repositions and regrasps blocks that need turning, and aligns each placement to the observed neighbor (Fig.~\ref{fig:behavior}). At arbitrary block headings stage~2 solves 3/200, failing mostly on unreachable grasps. Stage~3 solves 192/200 there (Wilson 95\% interval 92--98\%), up from 115/200 before target-word adaptation.

\paragraph{Which action accounts for the gain on rotated blocks?}
On the first 50 arbitrary-heading layouts per word, the frozen letter program succeeds on \textbf{97/100}. Disabling just its reorientation and relocation step reduces success to \textbf{1/100} on those same layouts (Table~\ref{tab:ablation}). The ablated program places 1.4 blocks on average. In 95 episodes it reaches a state where it cannot grasp any remaining block at its current heading.

\paragraph{Ethernet.}
The warped replay and initial program both score 0/50 on displaced layouts. The stage-1 snapshot revises the pickup and adds feedback corrections, reaching 14/50. Revising across layouts with ground-truth state raises success to 48/50. Holding the stage-2 logic fixed and substituting visual estimates for ground-truth input gives 19/50. Revising with visual feedback changes how the program handles failures: it retries empty grasps, plans the handover from the observed in-hand pose, and waits for lateral alignment before pushing through the latch. Under the realistic sensor model, the frozen program succeeds in 91/150 episodes across three runs on the same layouts (61\%, 95\% layout-bootstrap interval 49--72\%).

\paragraph{External baseline.}
With GT checks, ASPIRE-style evolution solves 145/200 letter layouts. On Ethernet it solves 1/50 from the handover state. Stage~3 used $\geq$23.8M fresh tokens across $\sim$240 recorded development episodes versus 3.5M across $\sim$550 for ASPIRE-style evolution. Fresh tokens count input, cache writes, and output. The stage~3 tally excludes sensor-schedule tokens.

\subsection{Second Embodiment}
\label{sec:embodiment}
We transfer the letter task to the humanoid as in Sec.~\ref{sec:stage2} and then apply the vision transition with the same perception interfaces (41 agent revisions on two pools of 60 development layouts; Supp.~D).

\paragraph{Results.}
On the 200 held-out gripper-platform layouts, an intermediate ground-truth version succeeds on 111 (55.5\%; 49--62\%), failing mostly on blocks beyond reach of the fixed stance. The final program is evaluated on 200 new layouts, generated after its code was frozen and accepted only if the policy's own planner can pick up and replace every block (about one in six candidates), so layouts it deems ungraspable from the start are excluded. It succeeds on 185/200 with ground-truth state (92.5\%; 88--95\%) and on 192/200 after the vision transition (96\%; 92--98\%; 96/100 per word).

\paragraph{What the new body changes.}
The evolved program keeps the gripper program's order of operations and rewrites the steps that depend on the gripper (Fig.~\ref{fig:behavior}). It pinches blocks from above across the tray, turns a block in place when its readable heading does not expose those faces, first clears neighbors that the open hand would touch, and pushes the row along the tray before inserting the last block. The push compensates for a modeling error: the simulated tray's flat collision floor is about 280\,mm long, while the seven blocks occupy 281--284\,mm.

\subsection{Q3: Online Agent with Skills}
Each Opus~5.5 episode starts with a fresh agent using the vision interface of Sec.~\ref{sec:stage4}. Table~\ref{tab:skills} compares full skills with four variants: no document, generic content in the same format, skills without measured tray facts, and RGB with projection at known heights. We generated evaluation layouts after distillation on \texttt{DEMOEVO} and reused the document unchanged on \texttt{IMPROVE}.

For Opus~5.5 on the same 20 held-out simulated layouts, distilled skills raise success from 25\% (5/20) to 70\% (14/20), reduce mean motion commands per episode from 312 to 194 (38\%), and reduce median token use per episode from 76M to 48M (37\%, including cache reads). The Wilson 95\% intervals for success are 11--47\% without skills and 48--85\% with skills. The unchanged document yields 7/10 successes on each word, including \texttt{IMPROVE}, which was held out from distillation.

The format-only document reduces mean motion commands to 238 but leaves success at 5/20. Removing the measured tray facts from the full skills preserves 14/20 successes. Without skills, collisions and blocks left on the rim account for most failures. With skills, the most frequent failure is a $90^\circ$ heading error in the oblique head view, also the leading failure with RGB only (8/20 successes). A full-skill episode takes about an hour and most of its tokens are cached.

As in-context baselines, we replace the skills with one recorded successful simulated execution of the task (keyframe images and the command sequence), formatted after RoboICL~\cite{liu2026roboicl} or GPT-Policy~\cite{cheng2026context}, on the same scenes and interface. They succeed on 8/20 and 7/20 (Wilson 22--61\% and 18--57\%), versus 14/20 with skills; about half of their 25 failures are $90^\circ$ heading misreadings, and 5 place all seven letters but exceed the penetration limit.
An audit of the Opus runs found tool-use rule deviations in 15/20 episodes with full skills and 4/20 without skills. Among episodes with no deviations, success was 4/5 and 5/16, respectively. These post hoc subsets cover different numbers of layouts. The audit found no access to simulator state or the scorer (Supp.~E).

\begin{figure}[t]
\centering
\includegraphics[width=\linewidth]{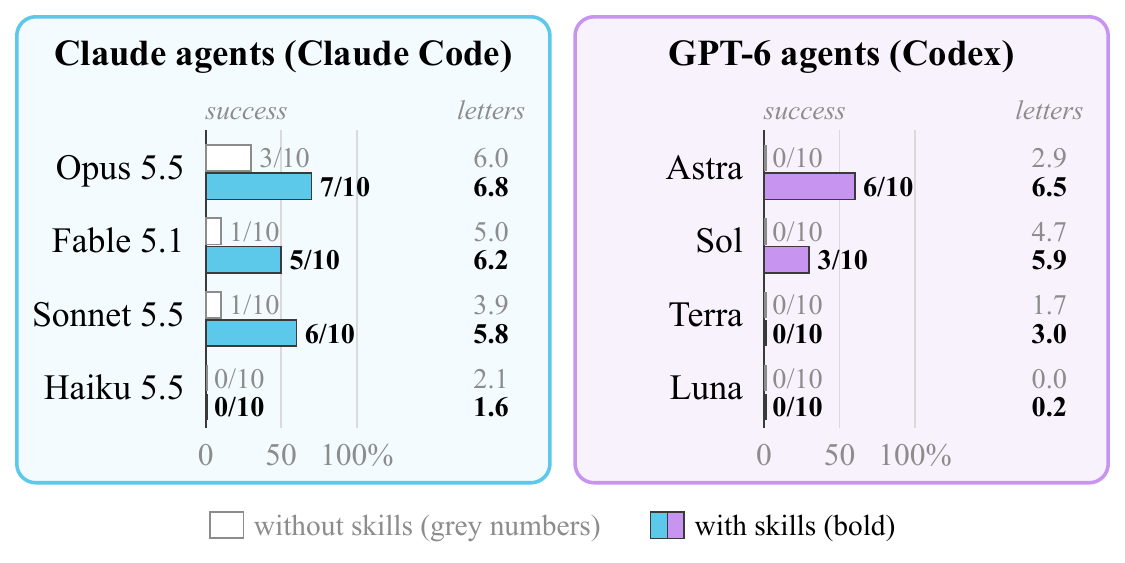}
\caption{The same skill files across agent models on ten held-out \texttt{DEMOEVO} layouts: success and mean readable letters placed (of 7), without (grey) and with skills (bold, colored); GPT-6 at high effort.}
\label{fig:models}
\end{figure}

\paragraph{The same skills across models.}
We test the unchanged skills on seven further models using ten \texttt{DEMOEVO} layouts (Fig.~\ref{fig:models}). In both conditions, OpenAI agents use high reasoning effort and a continue-until-done rule (Supp.~E). Skills raise successes from 1 to 6 for Sonnet~5.5, 1 to 5 for Fable~5.1, 0 to 6 for GPT-6 Astra, and 0 to 3 for GPT-6.1 Sol. Haiku, Terra, and Luna score 0/10 either way. All Astra and Sol successes included a multi-command call, and counted under the prespecified scoring rule (Supp.~E).

\begin{table}[t]
\centering
\small
\setlength{\tabcolsep}{3pt}
\begin{tabular}{lccc}
\toprule
Skill condition & Success & Completion & Actions \\
\midrule
No skills & 5/20 & 6.25 & 312 \\
Format only (generic content) & 5/20 & 6.15 & 238 \\
Full skills & 14/20 & 6.75 & 194 \\
Skills, no scene facts & 14/20 & 6.45 & 228 \\
Full skills, RGB only & 8/20 & 6.15 & 227 \\
\midrule
RoboICL-style demo & 8/20 & 6.05 & 236 \\
GPT-Policy-style demo & 7/20 & 5.80 & 248 \\
\midrule
Offline program (reference) & 19/20 & 6.75 & -- \\
\bottomrule
\end{tabular}
\caption{Online LLM agent (Opus~5.5), 10 \texttt{DEMOEVO} and 10 \texttt{IMPROVE} layouts per condition. On these 20 layouts, Opus succeeded only with skills on 10 and only without skills on one. Demo baselines replace the skills with one recorded successful execution. Completion: readable blocks placed (of 7). Actions: mean motion commands (budget 600).}
\label{tab:skills}

\vspace{8pt}
\centering\small
\setlength{\tabcolsep}{4pt}
\begin{tabular}{lcc}
\toprule
Variant & Letters & Ethernet \\
\midrule
\multicolumn{3}{l}{\emph{Frozen letter program, same 100 layouts}} \\
Reorientation / relocation enabled & \textbf{97/100} & N/A \\
Reorientation / relocation disabled & \textbf{1/100} & N/A \\
\midrule
\multicolumn{3}{l}{\emph{Stage 2 development, GT evaluation}} \\
Full stage 2 & 200/200 & 48/50 \\
Parameter edits only & 2/200 & 0/50 \\
No demonstration & -- & 0/50 \\
\midrule
\multicolumn{3}{l}{\emph{Vision program, realistic sensor evaluation}} \\
Full program & 192/200 & 91/150 \\
No execution examples & 187/200 & 55/150 \\
Ideal-depth development$^{*}$ & 172/200 & 11/50 \\
\bottomrule
\end{tabular}
\caption{Success on held-out simulated layouts. Top: the same frozen program with one action step toggled on the first 50 arbitrary-heading layouts per word. Middle: full stage~2 achieves 200/200 on fixed-heading letter layouts in the original demonstration scene; the no-demonstration control was run on Ethernet only. Bottom: letter variants repeat word adaptation; Ethernet full and no-examples variants run three times on the same 50 layouts. $^{*}$The letter agent retained one rule from eight diagnostic episodes under the realistic sensor model.}
\label{tab:ablation}
\end{table}

\subsection{Q4: Real Robot}
We deploy the frozen vision-only program $p_3$ with the same perception models and the calibrated robot cameras. The robot spells \texttt{DEMOEVO} from two layouts, including one with rotated and upside-down blocks, and \texttt{IMPROVE} from a third (Fig.~\ref{fig:overview}, bottom right). These letter runs take 7--9\,min each. For Ethernet, we count a hardware trial as successful if the plug is seated in the port at the end of the run. All four trials meet this criterion, each taking 2.5--3\,min. The reconstructed robot projected at the measured joints overlaps the real arm with a median mask IoU of 0.76 (Fig.~\ref{fig:real2sim}). We evaluate the online agent in simulation only.

\subsection{Ablations}
\paragraph{Revising the demonstrated logic.}
Table~\ref{tab:ablation} compares stage-2 programs with ground-truth inputs. With only parameter edits, 148 of 200 fixed-heading letter layouts fail the reachability check before any motion. On Ethernet, 15 development rounds yield a program that grasps in 44/50 layouts and hands over in 35, but never aligns the plug. Without the demonstration, an agent given the same scene, primitives, and ground-truth state scores 0/50 under the shared scorer (3/50 under its own verifier).

\paragraph{Revising with visual feedback.}
With ideal-depth development, most Ethernet failures under the realistic sensor model occur before handover. For letters, placement servoing most often fails to converge. Execution examples improve Ethernet success by 24 percentage points (paired 95\% interval 7--41), mainly through handovers and seatings. Their effect on letter word adaptation is smaller (192/200 with examples, 187/200 without).

\section{Limitations}
Each task uses one demonstration and one evolution run, leaving run-to-run variation unmeasured. Humanoid tests cover one simulated task on layouts reachable from a fixed stance. Transfer depends on reconstruction and calibration accuracy. The vision policy fails on about two fifths of simulated Ethernet insertions. The online agent takes longer and uses more tokens than the offline program, and its skills target one interface.

\section{Conclusion}
\label{sec:conclusion}
From one demonstration, \method\ evolves a vision-only program that runs zero-shot on the real robot, and distills skills that raise the success of online agents across words and model families. In the Opus~5.5 comparison, skills also reduce motion commands and token use.

\label{sec:mainend}
{\small
\bibliographystyle{ieeenat_fullname}
\bibliography{main}
}

\end{document}